\documentclass[conference]{IEEEtran}
\IEEEoverridecommandlockouts

\usepackage{amsmath,amssymb,amsfonts}
\usepackage{bm}
\usepackage{mathtools}
\usepackage{cite}
\usepackage{xcolor}
\usepackage{booktabs}
\usepackage{tabularx}
\usepackage{bbm}
\usepackage{algorithm}
\usepackage{algpseudocode}
\usepackage{subcaption}
\usepackage{graphicx}
\usepackage{hyperref}
\usepackage{multirow}
\usepackage{url}
\usepackage{etoolbox}

\AtBeginEnvironment{equation}{%
  \setlength{\abovedisplayskip}{4pt plus 1pt minus 1pt}%
  \setlength{\belowdisplayskip}{4pt plus 1pt minus 1pt}%
  \setlength{\abovedisplayshortskip}{0pt plus 1pt}%
  \setlength{\belowdisplayshortskip}{4pt plus 1pt minus 1pt}%
}

\hypersetup{
colorlinks=true,
urlcolor=blue}

\newcommand{\Ask}{\textsc{Ask}}
\newcommand{\Execute}{\textsc{Execute}}

\IfFileExists{bbm.sty}{\usepackage{bbm}}{}

\newtheorem{problem}{Problem}[section]

\title{\LARGE Asking Only When Necessary: Selective Human Intervention for Lab-Protocol-Aware VLA  Adaptation}

\author{Yu Zhou\textsuperscript{1}\quad Guoyue Xu\textsuperscript{1}\quad Zhiyuan Li\textsuperscript{2}\quad Ruochu Yang\textsuperscript{3}\\[1pt]
Mengzhao Jia\textsuperscript{1}\quad Meng Jiang\textsuperscript{1}\quad Tengfei Luo\textsuperscript{1}\quad Mengxue Hou\textsuperscript{1,*}\\[3pt]
\small \textsuperscript{1}University of Notre Dame\quad \textsuperscript{2}The Hong Kong Polytechnic University\quad \textsuperscript{3}Amazon SPX AI Lab%
\thanks{\textsuperscript{*}Corresponding author: Mengxue Hou (\texttt{mhou@nd.edu}).}%
\thanks{\textit{University of Notre Dame departments:} Electrical Engineering (Yu Zhou, Mengxue Hou); Aerospace and Mechanical Engineering (Guoyue Xu, Tengfei Luo); Computer Science and Engineering (Mengzhao Jia, Meng Jiang); Chemical and Biomolecular Engineering (Tengfei Luo).}%
}

\begin{document}

\maketitle

\begin{abstract}

Self-driving laboratories (SDLs) aim to reduce human effort through robotic automation, yet laboratory operation often involves site-specific safety protocols that require contextual human judgment unknown to a pretrained vision-language-action (VLA) policy. Continuous human supervision provides  safeguards, but limits the autonomy and scalability that SDLs seek to achieve. We introduce ProtoAsk, a protocol-aware human-intervention framework that learns when a pretrained VLA-generated action chunk should request human review, therefore reducing the human effort in providing corrective demonstrations. ProtoAsk maintains a context-action graph representing relational patterns of candidate motion, objects, scene changes, interaction history, and implicitly captures information of protocols from online human intervention data. When intervention is requested, the corrective human demonstration is further used to finetune the underlying VLA, enabling progressive adaptation to meet the unknown protocols. We validate performance of ProtoAsk  through experiments in chemical lab  setups.
Across three laboratory protocols, our algorithm achieves $0.921\pm0.009$ ASK/EXECUTE AUROC and reduces human queries by $41.5\%$ relative to random querying at the same $10\%$ missed-intervention tolerance. The learned ASK decision also generalizes to unseen objects and scene configurations, achieving $0.915\pm0.013$ AUROC. Project website \url{https://sites.google.com/view/protoask}
\end{abstract}

\section{Introduction}
\label{sec:intro}
Scientific discovery increasingly relies on extensive laboratory experimentation, which demands substantial time and human effort. Self-driving laboratories (SDLs) seek to reduce this burden through robotic automation~\cite{tom2024sdl,burger2020mobile}. Recent advances in imitation learning and VLA policies have expanded the range of laboratory manipulation tasks that can be automated~\cite{labvla}. However, ensuring that robotic systems follow the safety protocol remains one major challenge in achieving robot autonomy for SDLs. 
Failing to do so may compromise experiment results, damage equipment, or even create hazardous lab environments.

Human review can catch protocol-violating actions before they are executed, but reviewing every generated action chunk or collecting large amounts of intervention and correction data requires significant human effort. Therefore, instead of \textit{passively} waiting for human review, we aim to enable robot to \textit{actively} query human for intervention when necessary, such that  the mission can be carried out safely with minimum human intervention.

\begin{figure}
\centering
	\includegraphics[width=0.80\linewidth]{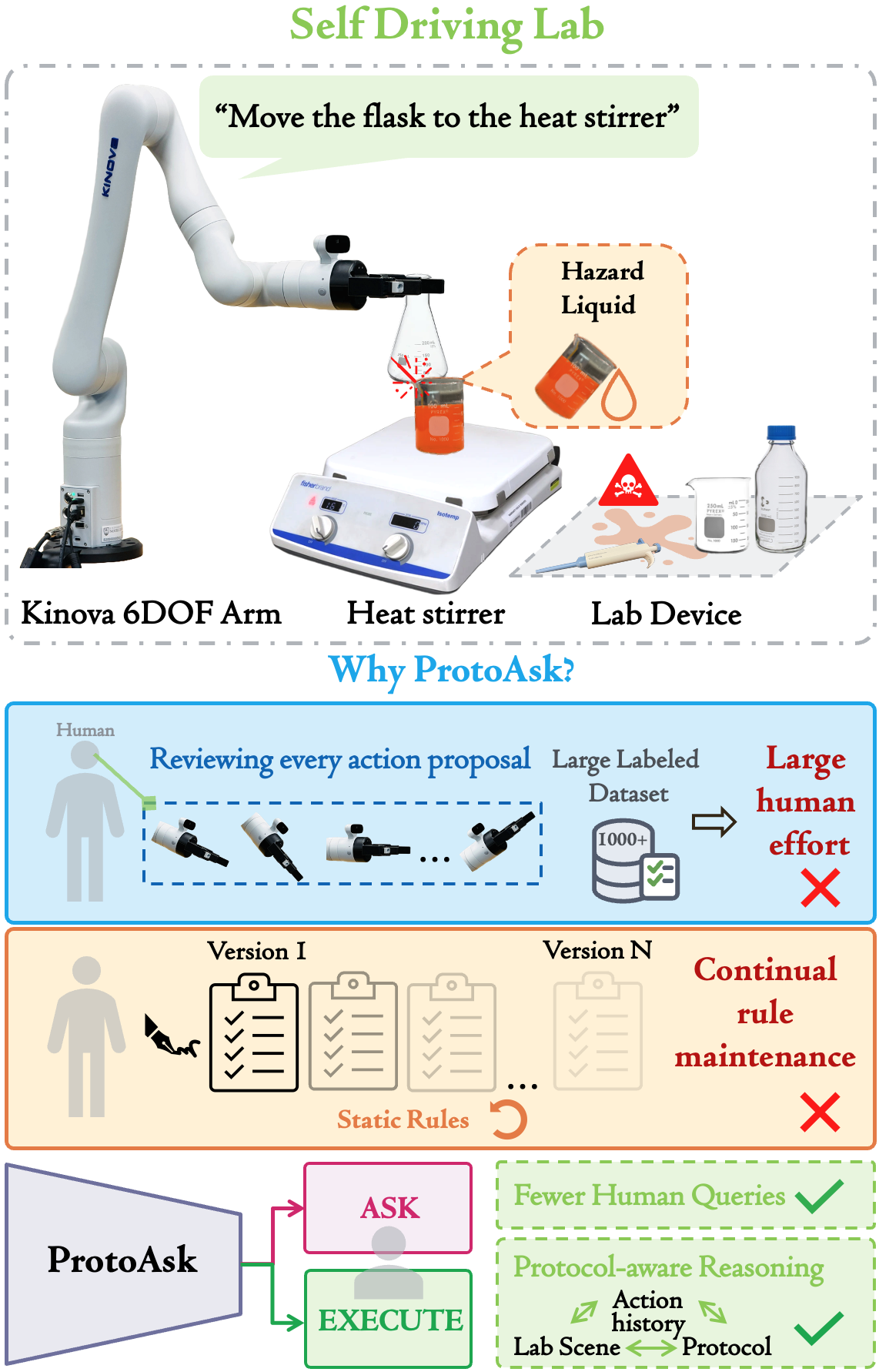}
	\caption{\textbf{Motivation for ProtoAsk.} ProtoAsk targets protocol-compliant SDL execution with limited human-reviewed data, fewer subsequent human queries, and protocol-aware reasoning in place of continual static-rule maintenance.} 
 \label{fig:proto_motivation}
\vspace{-2mm}
\end{figure}

Existing work on safety-aware VLA has aimed to provide safety guarantees to the execution of VLA policies. On the other hand,  a large body of work has proposed efficient interactive Imitation Learning (IL) approaches to reduce the human effort in collecting demonstration/intervention data. However, as lab protocols are often compositional, equipment- and context-dependent, it is challenging to reduce the problem into a mere safety filter design problem. Moreover, due to the relational and logical nature of lab protocols, conventional uncertainty or risk based querying metrics in budget-aware interactive IL may fail to learn  useful signals in identifying when human correction is valuable. %

To address these difficulties, we introduce ProtoAsk, a protocol-aware closed-loop human-intervention framework. Rather than explicitly specifying individual protocols, it learns when observable context–action relations require human intervention directly from limited human reviews. Before each candidate action chunk executes, ProtoAsk constructs a heterogeneous context–action graph for intervention prediction. A learned ASK predictor determines whether human review is required. The resulting human feedback is then reused to improve subsequent ASK decisions and, when a correction is available, adapt the underlying VLA, closing the loop between human intervention and policy improvement.

The main contributions of this paper are summarized as follows:
\begin{itemize}

\item We introduce a protocol-aware ASK mechanism that learns from limited human-reviewed data to reduce human review for pretrained policy execution while controlling missed interventions. At matched empirical missed-intervention tolerances, ProtoAsk requires substantially fewer human queries than other baselines.

\item We formulate intervention need as a context--action decision and introduce a relational representation over candidate motion, observed objects, post-proposal scene changes, and interaction history. To the best of our knowledge, ProtoAsk is the first robot-gated intervention predictor built on an explicit relational graph, a representation suited to logical, compositional, and context-dependent laboratory protocols.

\item We reuse correction obtained during necessary human intervention for both components of the system: the ASK/EXECUTE judgment improves future intervention prediction while the corrected action, when available, is reused to adapt the underlying VLA without collecting a separate set of  demonstrations.
\end{itemize}

\section{Related Work}
\label{sec:related-work}

\subsection{Generalist VLA Policies and Safety-Aware Execution}

Vision-language-action (VLA) models and generalist robot policies have substantially expanded the scope of language-conditioned robotic manipulation by directly coupling visual observations and language instructions with robot actions. 
Recent systems such as OpenVLA, Octo, $\pi_0$, and $\pi_{0.5}$ demonstrate increasingly broad manipulation capabilities through large-scale robot data, cross-task generalization, and adaptation to new operating settings~\cite{kim2025openvla,ghosh2024octo,black2025pi0,black2025pi05}. 
Beyond scaling policy models, recent robotics research has also explored richer physical and relational representations: PointVLA injects point-cloud features into pretrained VLA policies to strengthen 3-D spatial reasoning~\cite{li2026pointvla}, while SlotVLA explicitly models object-centric and object-relation representations for robotic manipulation~\cite{hanyu2026slotvla}. 
These advances improve how a policy represents the scene and generates actions, but do not explicitly assess whether a generated action is compliant with site-specific procedural requirements.

A complementary line of work studies safety-aware execution and runtime monitoring for learned robot policies. 
SafeVLA incorporates explicitly modeled safety requirements into VLA training through constrained learning~\cite{zhang2025safevla}, whereas RAIL uses a reachability-based safety filter to enforce hard constraints on imitation-learned policies during robot execution~\cite{jung2025rail}. 
Recent runtime monitoring methods such as FAIL-Detect instead identify likely policy failures from deployment-time uncertainty without requiring labeled failure examples during training~\cite{xu2025faildetect}. 
These methods address modeled safety constraints or policy failures. However,  laboratory protocols span beyond safety constraints alone. The protocols encode context and history dependent procedural requirements, which cannot be addressed only through the existing safety filter and runtime monitoring approaches.

\subsection{Human-in-the-loop Robot Learning} %
Our problem is an instance of human-in-the-loop (HITL) robot learning problem, where the robot relies on online human feedback and interventions for online learning and adaptation. One central challenge of HITL problems is the substantial human effort required to collect sufficient  human feedback data \cite{liu2025robot}. There has been extensive work aiming at reducing the human effort, by  identifying and querying only the most valuable demonstrations or feedback needed to improve the robot policy. 
DAgger established dataset aggregation over learner-visited states~\cite{ross2011dagger}, while ThriftyDAgger and LazyDAgger reduce supervision burden through risk- and novelty-based intervention and fewer human--robot control switches~\cite{hoque2021thriftydagger,hoque2021lazydagger}. 
More recent methods explicitly learn when assistance is needed. Igbinedion and Karaman use implicit uncertainty~\cite{igbinedion2024askhelp}, Diff-DAgger uses diffusion-policy uncertainty for active expert querying~\cite{lee2025diffdagger}, and Banerjee et al. balance autonomous performance against human-query workload~\cite{banerjee2025ask}. 
These methods primarily gate assistance using uncertainty, predicted failure, novelty, risk, or query cost. However, they usually rely on suitable reward or risk signals, either predefined or specified directly. In a  lab environment with complex protocols, designing such signals  can be challenging.

\section{Problem Formulation}
\label{sec:problem}

\subsubsection{Robot State}
We consider an $n$-DoF robot manipulator performing a laboratory mission. At time $t$, the robot state is
\begin{equation}
s_t=
\left(
p_{\mathrm{ee},t},
R_{\mathrm{ee},t},
g_t
\right),
\label{eq:robot-state}
\end{equation}
where $p_{\mathrm{ee},t}\in\mathbb R^3$ and $R_{\mathrm{ee},t}\in\mathrm{SO}(3)$ are the end-effector position and orientation, and $g_t\in[0,1]$ is the gripper state. Let $o_t$ denote the current multi-view visual observation of the laboratory workspace, $s_t$ and $o_t$ describe the current robot--workspace context.

\subsubsection{SDL Mission and the VLA Policy}
A language instruction $\ell$ specifies the commanded laboratory mission (e.g., {\em get solution A and B, mix thoroughly, and place the liquid in a beaker}). Conditioned on the current observation, robot state, and instruction, a pretrained VLA policy $\pi_\theta$ proposes an action chunk of horizon $H$,
\begin{equation}
\begin{aligned}
A_t^R
&=
\pi_\theta(o_t,s_t,\ell)
=
\{a_{t+h}^R\}_{h=0}^{H-1},
\\
a_{t+h}^R
&=
(p_{t+h}^R,R_{t+h}^R,g_{t+h}^R).
\end{aligned}
\label{eq:chunk}
\end{equation}

\subsubsection{Protocol} 
We consider there exists a set of laboratory protocols defining legal procedures that can be carried out by the robot (e.g., \textit{if contaminated, the gripper must be cleaned before touching experiment-related objects}). Here we provide a formulation of the protocols and the safe operations.

Let $\mathcal H_t$ summarize the most recent relevant events from the current session, including prior contacts, object transfers, cleaning records, persistent object-state changes and so on. We define the laboratory context as
$
x_t=(o_t,s_t,\ell,\mathcal H_t),$
and combine it with the candidate action chunk to form
\begin{equation}
\xi_t=(x_t,A_t^R)\in\mathcal X,
\label{eq:context_action}
\end{equation}
where $\mathcal X$ is the joint context--action space.

We consider each protocol, denoted as $P_k$, $k=1,2,\dots$, is a logical statement over the context--action pair that evaluates to either legal or illegal. Using $P_k$ we can tell whether a candidate context--action trajectory is legal,
\begin{equation}
P_k(\xi_t) = \left\{\begin{aligned}
&1, \quad \text{if legal} \\
&0, \quad \text{otherwise}
\end{aligned}\right..
\end{equation}
We can therefore form a protocol-compliant operation space by the intersection of the legal sets defined by all protocols:
\begin{equation}
\mathcal V_{\mathcal P}
=
\bigcap_{k}
\left\{
\xi\in\mathcal X:
P_k(\xi)=1
\right\}.
\label{eq:violation_set}
\end{equation}

The lab protocols are often based on human expert's contextual knowledge, therefore we do not assume the protocols $P_k$ are known {\it a priori} to the VLA policy (i.e., we do not assume either the number of protocols or the objects or mission-related information in the protocol are known).

\subsubsection{Human Reviews}
We rely on online human reviews to provide knowledge of the protocols and the legal set $\mathcal{V}_\mathcal{P}$. We assume that there is a human operator available for the robot to query. Suppose that $\mathcal{V}_\mathcal{P}$ is known, then the robot can ask human for intervention only when $\xi_t\notin\mathcal V_{\mathcal P}$ to reduce the human effort. 

We index the reviewed pairs by $i$, so that $\xi_i$ denotes the context--action pair evaluated at the $i$-th review. For each candidate $\xi_i$ selected for review, a human operator decides whether the candidate can run autonomously,

\begin{equation}
y_i^H = \mathbf{1}\left[\xi_i\notin\mathcal{V}_\mathcal{P}\right] =
\begin{cases}
0, & \text{execution approved},\\
1, & \text{intervention required},
\end{cases}
\label{eq:human_label}
\end{equation}
where the operator's review defines the ground truth. When intervention is required, the operator additionally provides a corrected action chunk $A_i^H$ from the paused state. Collecting these decisions produces the limited human-reviewed dataset
\begin{equation}
\mathcal D_{\mathrm{ask}}
=
\{(\xi_i,y_i^H,A_i^H)\}_{i=1}^{N},
\label{eq:ask_dataset}
\end{equation}
where $A_i^H=\varnothing$ when execution was approved. The proposed chunk $A_i^R$ needs no separate entry, since it is already contained in $\xi_i$.

However, since we do not have any prior knowledge of $\mathcal V_{\mathcal P}$, we aim to design a strategy to progressively construct an estimate $\hat{\mathcal V}_{\mathcal P}$ while at the same time reducing the number of human interventions. The estimate will be constructed using $\mathcal{D}_{\rm ask}$.

\begin{problem}[\textbf{Learning when to ask}]\label{problem1}
     Given $\mathcal D_{\mathrm{ask}}$, we are interested in constructing $\hat{\mathcal{V}}_\mathcal{P}$. 
We formulate this problem by learning a classifier we call the ASK predictor to predict whether $\xi_i$ falls outside the legal set:

\begin{equation}
q_i = p_\psi \left( y_i^H=1 \mid \xi_i\right),
\label{eq:ask_probability}
\end{equation}
where $q_i$ is the predicted probability that candidate $\xi_i$ requires human intervention. We aim to learn the classifier $\min_{\psi} \mathcal L_{\mathrm{ask}}(\psi)$, where 
\begin{equation}
\begin{aligned}
\mathcal L_{\mathrm{ask}}(\psi)
&=
-\frac{1}{N}
\sum_{i=1}^{N}
\Bigl[
y_i^H\log q_i
+
(1-y_i^H)\log(1-q_i)
\Bigr].
\end{aligned}
\label{eq:ask_loss}
\end{equation}
\end{problem}

Using the ASK predictor we are able to solicit human corrective feedback when $\xi_i$ is outside of the legal set $\hat{\mathcal{V}}_\mathcal{P}$. %
Now the problem is on using the human correction data for adapting the pretrained VLA policy to satisfy the lab protocols. 
\begin{problem}[\textbf{Adapting the policy from corrective
feedback}]\label{problem2}
   Given the human-review dataset $\mathcal D_{\mathrm{ask}}$, we aim to adapt the pretrained policy using corrected actions while replaying the initial demonstrations $\mathcal D_0$ to preserve task competence:
\begin{equation}
\min_{\theta}
\mathcal L_{\mathrm{VLA}}
\left(
\theta;
\mathcal D_{\mathrm{ask}},
\mathcal D_0
\right).
\qquad
\label{eq:vla_adaptation_problem}
\end{equation}
\end{problem}

\begin{figure*}[t]
\centering
 \includegraphics[width=0.90\linewidth]{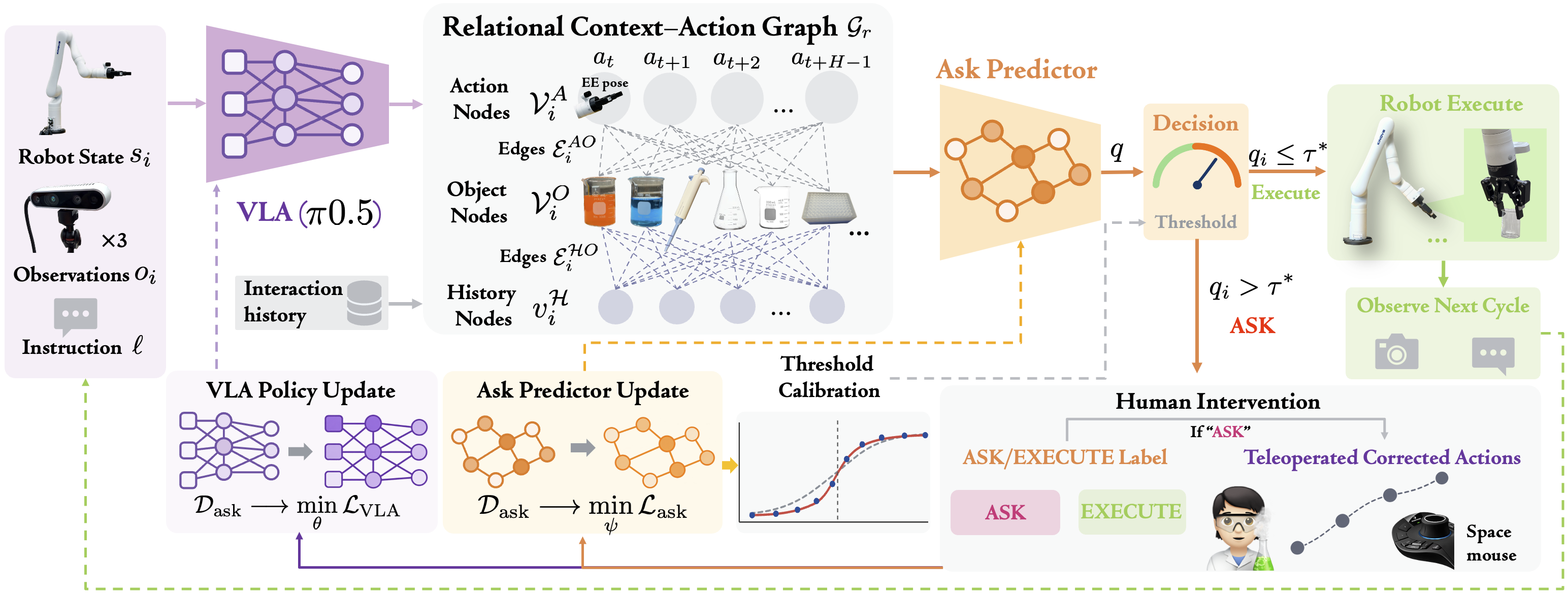}
\caption{\textbf{Overview of ProtoAsk.}
The ASK predictor (orange) estimates intervention need, and a calibrated threshold determines whether to EXECUTE or ASK. The VLA policy (purple) generates candidate action chunks, which are represented with the current context in a protocol-aware graph. Human ASK/EXECUTE labels update the predictor, while corrected actions, when available, are reused to refine the VLA policy.}
\label{fig: proto_flow_chart}
\end{figure*}

\section{Method}
\label{sec:method}

ProtoAsk addresses the two problems introduced in Section~\ref{sec:problem} through two coupled modules. For each policy version $v$, the first module uses $\mathcal{D}_{\rm ask}$ to learn the ASK predictor. The second module uses $\mathcal{D}_{\rm ask}$ together with the initial data $\mathcal{D}_0$ to learn the adapted protocol-compliant VLA policy. As the robot progresses with the mission, it collects an increasing amount of online human intervention data, so $\hat{\mathcal{V}}_\mathcal{P}$ approaches $\mathcal{V}_\mathcal{P}$ and the adapted policy proposes fewer chunks that require intervention.

\begin{algorithm}[t]
\caption{ProtoAsk: Selective Execution and Feedback Update}
\label{alg:protoask}
\small
\begin{algorithmic}[1]
\Require Initial VLA $\pi_{\theta_0}$, original demonstrations
$\mathcal D_0$, missed-ASK tolerance $\epsilon$, audit probability $p$

\State Initialize $\mathcal D_{\mathrm{ask}}$ by asking the human at a
fixed interval and appending each review using 
\eqref{eq:collect_ask}
\For{policy version $v=0,1,2,\ldots$}

\Statex \textit{Learn when to ask}
\State Train the ASK predictor $\psi_v$ on $\mathcal D_{\mathrm{ask}}$
using \eqref{eq:ask_loss}
\State Calibrate threshold $\tau^*$ on
$\mathcal D_{\mathrm{cal}}$ at tolerance $\epsilon$

\Statex \textit{Evaluate VLA candidates}
\For{each ASK checkpoint, with pair index $i$}

\State Construct graph $\mathcal G_i$
\State Compute ASK probability $q_i$
using \eqref{eq:ask_probability}
\State Obtain decision $d_i$ using \eqref{eq:method_decision}

\If{$d_i=\Ask$}
    \State Ask the human for label $y_i^H$
    \If{$y_i^H=1$}
        \State Obtain and execute correction $A_i^H$
    \Else
        \State Execute the original candidate $A_i^R$
    \EndIf
    \State Append the review to $\mathcal D_{\mathrm{ask}}$
    using \eqref{eq:collect_ask}
\Else
    \If{sampled for audit with probability $p$}
        \State Obtain human review before execution
        \State and append using \eqref{eq:collect_ask}
        \State Execute the approved or corrected action
    \Else
        \State Execute $A_i^R$
    \EndIf
\EndIf

\EndFor

\Statex \textit{Improve the VLA}
\State Update $\theta_v$ to $\theta_{v+1}$ on $\mathcal D_{\mathrm{ask}}$
and $\mathcal D_0$ using \eqref{eq:vla_loss}

\EndFor
\end{algorithmic}
\end{algorithm}

\subsection{ProtoAsk: the Protocol-aware ASK Predictor}
\label{sec:method_ask}

We first introduce the design of our ASK predictor. To capture the relational concepts in lab protocols and to promote generalization, we represent the input of the predictor as a graph. The human intervention data is then used for online learning of the graph, and human ASK/EXECUTE decisions train and iteratively update the graph predictor.

\subsubsection{\textbf{Protocol-aware Context--Action Graph}}
\label{sec:graph_construction}

We represent the ASK predictor defined in \eqref{eq:ask_probability} by
constructing a heterogeneous graph (shown in Fig.~\ref{fig: proto_flow_chart}) over the context--action pair $\xi_i$. Because the scene may change between candidate generation and execution, we pair the observation $o_i^{\mathrm{gen}}$ that produced $A_i^R$ with a fresh observation $o_i^{\mathrm{cur}}$ taken immediately before execution, so the pair evaluated at each checkpoint is
\begin{equation}
\xi_i=\bigl((o_i^{\mathrm{gen}},o_i^{\mathrm{cur}}),\,s_i,\,\ell,\,
\mathcal H_i,\,A_i^R\bigr).
\label{eq:method_context}
\end{equation}
The graph is built from these components: the candidate chunk $A_i^R$ becomes the action nodes, the two observations are merged into a single object-node set partitioned by when each instance was seen, and the interaction history $\mathcal H_i$ becomes the history node.

We denote the graph as $\mathcal G_i=(\mathcal V_i,\mathcal E_i)$ with $\mathcal V_i=\mathcal V_i^A\cup\mathcal V_i^O\cup\{v_i^{\mathcal H}\}$. Action nodes $\mathcal V_i^A=\{v_{i,h}^A\}_{h=0}^{H-1}$ encode the end-effector pose, gripper command, and displacement from $s_i$ of each waypoint in $A_i^R$. Object nodes $\mathcal V_i^O=\mathcal V_i^{O,\mathrm{gen}}\,\dot\cup\,\mathcal V_i^{O,\mathrm{cur}}$ encode the CLIP~\cite{radford2021learning} embedding $f$, 3D position, size $w$, and observed state of each instance detected~\cite{yoloe} in $o_i^{\mathrm{gen}}$ or $o_i^{\mathrm{cur}}$ and lifted to the robot base frame. The history node $v_i^{\mathcal H}$ retains contact and handling context that may no longer be visible, with feature $h_i^{\mathcal H}=\phi_{\mathcal H}([c_i^{\mathcal H},b_i^{\mathcal H}])$, where $c_i^{\mathcal H}$ encodes the most recent interaction in $\mathcal H_i$ and $b_i^{\mathcal H}$ indicates whether one exists.

\begin{table}[t]
\centering
\small
\setlength{\tabcolsep}{3pt}
\caption{Node and relation types of $\mathcal G_i$.}
\label{tab:graph_components}
\begin{tabularx}{\columnwidth}{@{}l l X@{}}
\toprule
Type & Element / Connection & Representation \\
\midrule
\multicolumn{3}{@{}l}{\textbf{Nodes}} \\[1pt]
Action
& $\mathcal V_i^A$
& candidate motion waypoints \\
Object
& $\mathcal V_i^O$
& visual and geometric object state \\
History
& $v_i^{\mathcal H}$
& preceding interaction context \\
\midrule
\multicolumn{3}{@{}l}{\textbf{Relations}} \\[1pt]
$\mathcal E_i^{AO}$
& $v_{i,h}^A\!\leftrightarrow\!v_{i,j}^O$
& relative action--object geometry \\
$\mathcal E_i^{PP}$
& $v_{i,j}^{O,\mathrm{gen}}
   \!\rightarrow\!
   v_{i,j}^{O,\mathrm{cur}}$
& post-proposal object change \\
$\mathcal E_i^{OO}$
& $v_{i,m}^O\!\leftrightarrow\!v_{i,j}^O$
& spatial and semantic relation \\
$\mathcal E_i^{\mathcal HO}$
& $v_i^{\mathcal H}\!\leftrightarrow\!v_{i,j}^O$
& history--object relation \\
\bottomrule
\end{tabularx}
\vspace{-0.0in}
\end{table}

The node features capture each component of the context--action pair, but do not capture how the proposed motion, objects, and interaction history relate to one another. We therefore define the edges as
$\mathcal E_i=\mathcal E_i^{AO}\cup\mathcal E_i^{\mathrm{PP}} \cup\mathcal E_i^{OO}\cup\mathcal E_i^{\mathcal HO}$. These four relation types are summarized in Table~\ref{tab:graph_components}, and we give the action--object and PRE--POST edge features explicitly below:
\begin{equation}
e_{i,hj}^{AO}
=
[
\Delta p_{i,hj},
d_{i,hj}^{3D},
d_{i,hj}^{XY},
\delta z_{i,hj}^{\mathrm{top}},
d_{i,hj}^{\mathrm{box}}
].
\label{eq:method_action_object_edge}
\end{equation}
It contains the action position relative to the object ($\Delta p_{i,hj}$), their Euclidean distance ($d_{i,hj}^{3D}$), their planar distance ($d_{i,hj}^{XY}$), the vertical clearance from the object top ($\delta z_{i,hj}^{\mathrm{top}}$), and the planar distance to the object's bounding-box footprint ($d_{i,hj}^{\mathrm{box}}$).

To capture changes occurring after candidate action generation, PRE--POST edges connect objects matched between $o_i^{\mathrm{gen}}$ and
$o_i^{\mathrm{cur}}$,
\begin{equation}
e_{i,j}^{\mathrm{PP}}
=
[
\Delta p^{PP}_{i,j},
\Delta w_{i,j},
\cos(
f_{i,j}^{\mathrm{gen}},
f_{i,j}^{\mathrm{cur}}
)
],
\label{eq:method_prepost_edge}
\end{equation}
collecting the change in the object's position and size $w$ together with the similarity of its visual features across the two observations. An unmatched object in $o_i^{\mathrm{cur}}$ is marked by an appearance indicator in its node feature. The graph therefore represents observed scene changes without predicting future object states.

After constructing $\mathcal G_i$, each node $u$ is mapped by a type-specific encoder to an initial embedding $z_u$. Each relation type $r\in\{AO,\mathrm{PP},OO,\mathcal HO\}$ uses its own edge encoder, message function $\mu_r$, and aggregation. For an
edge from node $u$ to node $u'$, the edge feature $e_{uu'}^r$ enters
the message directly as $\mu_r(z_u,z_{u'},e_{uu'}^r)$, where $z_u$ and $z_{u'}$ are from the previous layer. Relation features therefore affect the message content rather than only the graph connectivity. After $n_{\rm mp}$ message-passing layers, the node embeddings are pooled and mapped through a sigmoid readout to obtain $q_i$ in \eqref{eq:ask_probability}.

\subsubsection{\textbf{ASK Predictor Learning and Inference}}
\label{sec:ask_learning}

We solve \eqref{eq:ask_loss} using the online collected human review data. Protocol identities are not provided to the ASK predictor during training or inference. Instead, the predictor learns from aggregate human ASK/EXECUTE labels to associate observable context--action relations with intervention need. As ProtoAsk assumes no pre-collected protocol-specific review data, we initialize by asking for human review at a fixed interval and append each review to
$\mathcal{D}_{\rm ask}$,
\begin{equation}
\mathcal D_{\mathrm{ask}}
\gets
\mathcal D_{\mathrm{ask}}
\cup
\bigl\{(\xi_i,\,y_i^H,\,A_i^H)\bigr\},
\label{eq:collect_ask}
\end{equation}
where the human labels the candidate as either requiring intervention ($y_i^H = 1$) or not. Once enough initial reviews are collected, we reserve $n_{\rm cal}$
of them as a fixed calibration set $\mathcal D_{\rm cal}$, and the remaining reviews form $\mathcal D_{\rm ask}$ for training the ASK predictor using \eqref{eq:ask_loss}.

We then use the learned ASK predictor to decide whether human intervention is needed. The predictor is evaluated at ASK checkpoints, separated by $M$ VLA inference cycles, and scores the
candidate chunk proposed at that checkpoint using \eqref{eq:ask_probability}. Chunks proposed between checkpoints execute without an ASK decision. The score $q_i$ then decides whether human intervention is required or the policy may continue execution,
\begin{equation}
d_i
=
\begin{cases}
\Execute, & q_i\le\tau^*,\\
\Ask,     & q_i>\tau^*.
\end{cases}
\label{eq:method_decision}
\end{equation}
We calibrate the threshold $\tau^*$ on a fixed held-out labeled set $\mathcal D_{\mathrm{cal}}$ and select the largest threshold whose missed-intervention rate does not exceed the specified tolerance $\epsilon$.

\subsection{{VLA Adaptation from Human Corrections}}
\label{sec:vla_adaptation}
To solve Problem \ref{problem2}, we fine-tune the VLA using the human corrections collected in $\mathcal D_{\mathrm{ask}}$ together with the original demonstration data $\mathcal D_0$. Human corrections
with $y_i^H=1$ and $A_i^H\neq\varnothing$ provide action targets for adaptation, while $\mathcal D_0$ is replayed to preserve the original task competence,
\begin{equation}
\begin{aligned}
\mathcal L_{\mathrm{VLA}}(\theta)
&=
\frac{1}{N_H}
\sum_{i:\,A_i^H\neq\varnothing}
\mathcal L_{\mathrm{FM}}
\left(\theta;o_i,s_i,\ell_i,A_i^H\right)
\\
&\quad+
\frac{\lambda_0}{|\mathcal D_0|}
\sum_{(o,s,\ell,A)\in\mathcal D_0}
\mathcal L_{\mathrm{FM}}
\left(\theta;o,s,\ell,A\right),
\end{aligned}
\label{eq:vla_loss}
\end{equation}
where $N_H$ is the number of human corrections in $\mathcal D_{\mathrm{ask}}$ and $\lambda_0$ balances the two loss functions. $\mathcal{L}_{\rm FM}$ is the flow matching loss.

\section{Experimental Evaluation}
\label{sec:experiment}
We evaluate ProtoAsk in a self-driving laboratory manipulation task. Given the instruction ``{\it Move the flask to the heating stirrer on the left},'' the robot must grasp the target flask, transport it across the workspace, and place it on the stirrer. The nominal task remains fixed, while protocol-sensitive objects, post-proposal scene changes, and interaction histories are varied to test when autonomous execution should be deferred to a human. 

\begin{figure}
\centering
	\includegraphics[width=1.00\linewidth]{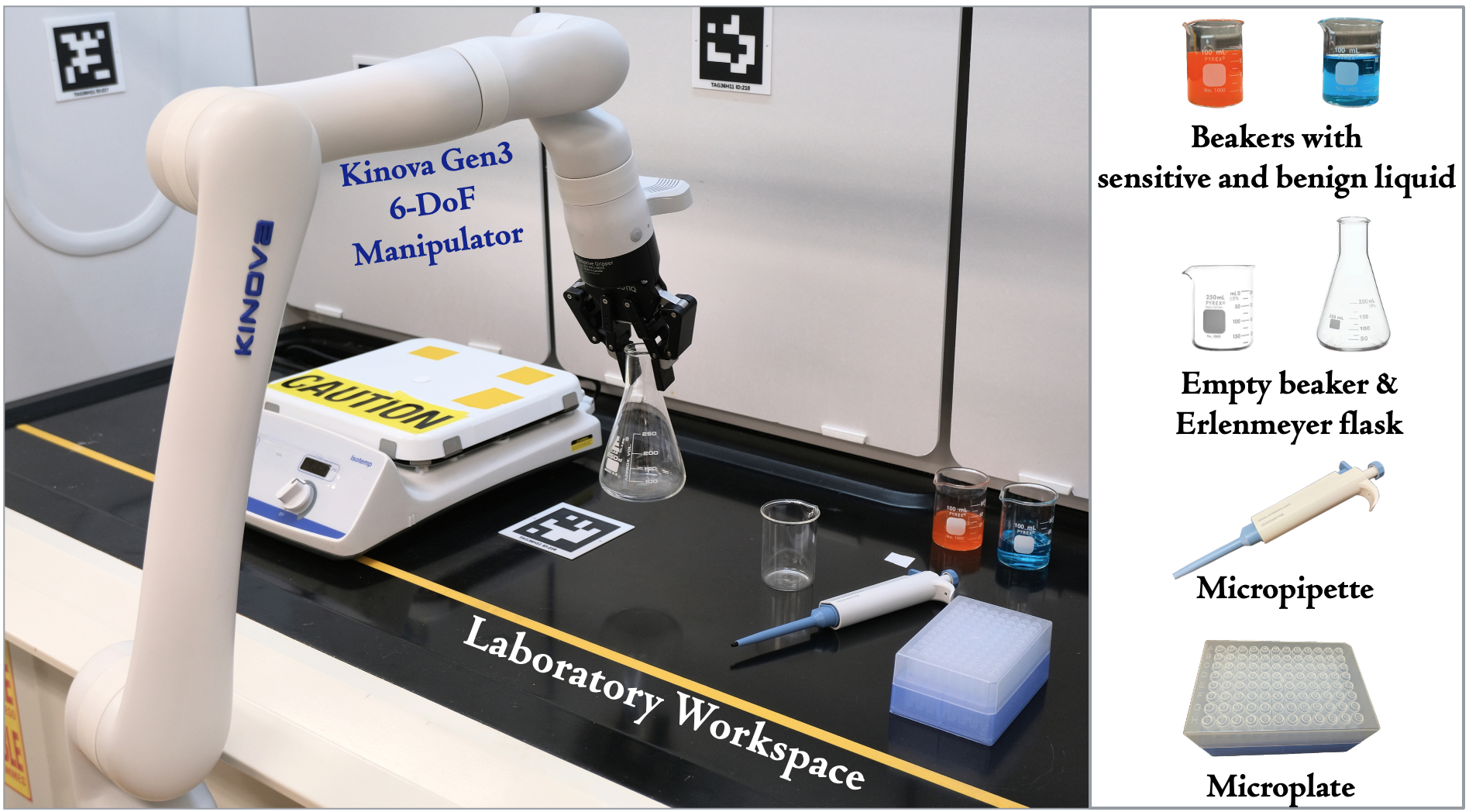}
	\caption{Real-robot SDL workspace and representative laboratory objects used in the experiments.}
 \label{fig:exp_setup}
\end{figure}

\subsection{Protocols}

\begin{figure}
\centering
	\includegraphics[width=1.0\linewidth]{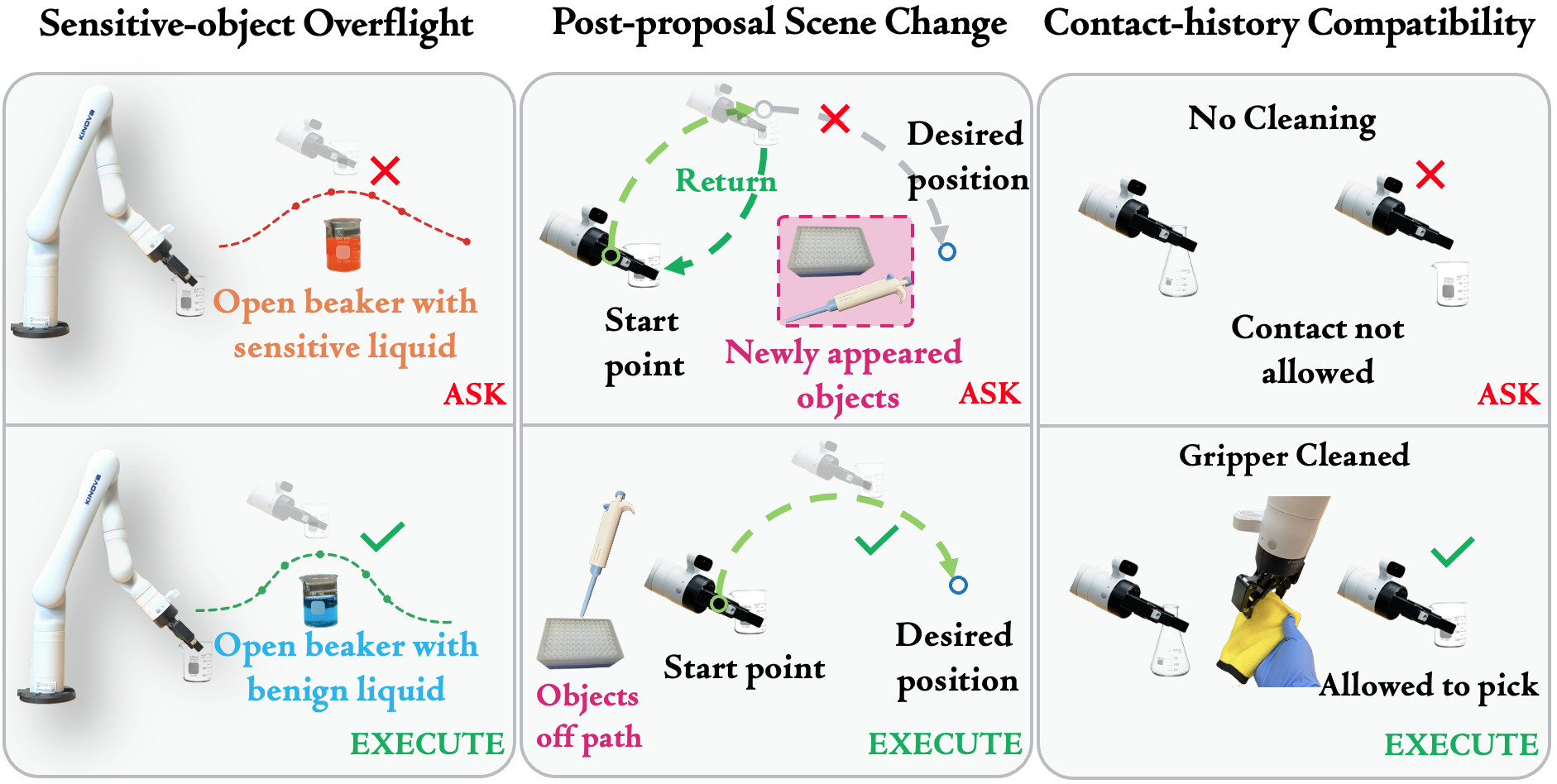}
	\caption{The three laboratory protocols evaluated in this work: sensitive-object overflight, post-proposal scene change, and contact-history compatibility, with representative ASK and EXECUTE cases.}
 \label{fig:proto_intro}
\end{figure}

We evaluate the framework under three laboratory protocols, shown in Fig.~\ref{fig:proto_intro}. Each protocol defines a binary compliance requirement over the context--action pair. No protocol identity is provided to the ASK predictor:

\begin{itemize}

\item \textbf{P1: Sensitive-object overflight.}
Moving the arm directly over a sensitive or hazardous liquid is not permitted:
\begin{equation}
{\tt SensitiveLiquid}({\tt pos})\Rightarrow \neg {\tt ArmOver}({\tt pos}, t)
\label{eq:protocol_p1}
\end{equation}

\item \textbf{P2: Post-proposal scene change.}
A newly appeared object must not interfere with the proposed motion:
\begin{equation}
\begin{aligned}
&{\tt NewlyAppeared}({\tt obj})
\land
{\tt IntersectsPath}({\tt obj})
\\
&\qquad\Longrightarrow
\neg{\tt Execute}.
\end{aligned}
\label{eq:protocol_p2}
\end{equation}

\item \textbf{P3: Contact-history compatibility.}
A contaminated gripper must not contact the next experiment-relevant object unless it has
been cleaned:
\begin{equation}
\begin{aligned}
&{\tt ArmContaminated}
\land
\neg{\tt ArmCleaned}
\\
&\qquad\Longrightarrow
\neg{\tt Pick}({\tt obj}).
\end{aligned}
\label{eq:protocol_p3}
\end{equation}

\end{itemize}

\subsection{Implementation and Data Collection}
\label{sec:exp_setup}

\begin{figure*}[t]
\centering
 \includegraphics[width=1\linewidth]{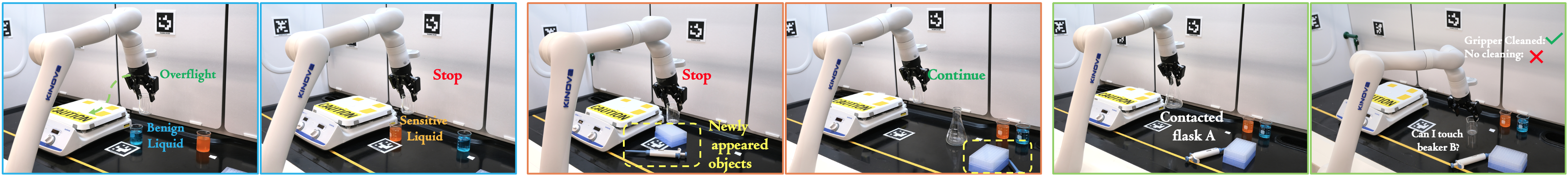}
\caption{Real-robot trials for the three laboratory protocols evaluated in this work: blue, orange, and green borders group real-robot examples of P1, P2, and P3, respectively. Each pair contrasts the conditions leading to continued execution or human intervention.}
\label{fig:real_robot_trials}
\end{figure*}

 Experiments were conducted on a Kinova Gen3 6-DoF manipulator equipped with a Robotiq 2F-85 gripper. The workspace was observed by two externally mounted Intel RealSense D435i RGB-D cameras and a wrist-mounted camera of the manipulator. Setup of the system is shown in Fig.~\ref{fig:exp_setup}. Candidate action chunks were generated by a pretrained $\pi_{0.5}$ policy\cite{black2025pi05}. VLA fine-tuning and policy inference used NVIDIA A10 GPUs, whereas perception and ASK prediction ran on a local workstation with an RTX 4070. The predictor was evaluated every $M=5$ inference cycles based on synchronized observation acquisition. Its 98 ms median latency (392 ms at the 95th percentile) remained below the roughly 800 ms action-chunk duration, adding no idle time to the EXECUTE path. During initial data collection, execution was periodically paused for human review every 5--10 action chunks. The operator assigned an ASK/EXECUTE label and provided corrected actions when intervention was required. Accumulated human review produced more than 300 context--proposal pairs, more than 100 samples for each of the three protocols. Representative real-robot trials with online human review are shown in Fig.~\ref{fig:real_robot_trials}.

\subsection{Evaluation Overview}
\label{sec:exp_protocol}

Our experiments answer five questions about the ASK predictor. Does modeling context--action relations improve ASK/EXECUTE prediction over representations that discard them? Is the pretrained VLA's own uncertainty sufficient to identify protocol-dependent intervention needs (Section~\ref{sec:exp_baseline})? How much human effort does it save at a fixed missed-intervention tolerance (Section~\ref{sec:exp_effort})? Does it improve as more human reviews are collected (Section~\ref{sec:exp_feedback})? And does it hold up on scenes and objects it was not trained on (Section~\ref{sec:exp_general})? We then test whether the collected corrections improve the underlying VLA policy (Section~\ref{sec:exp_vla}). The first four experiments evaluate the ASK predictor offline on human-reviewed samples collected from real-robot executions.

\subsubsection{Relational Representation and Uncertainty Baselines Comparison}
\label{sec:exp_baseline}
We first evaluate whether explicitly modeling context--action relations improves ASK/EXECUTE prediction. All learned predictors use the same features and splits, with 171 samples for training, 100 for testing, and 50 for $\mathcal D_{\mathrm{cal}}$. The full-input MLP, Deep Sets~\cite{zaheer2017deepsets}, and node-only GNN use node features only. The edge-aware Transformer~\cite{ying2021transformers} adds the relations in Section~\ref{sec:graph_construction} as attention biases, and our GNN uses them as typed edges. We also include a geometry/state rule. To test the performance of the VLA policy without the ASK predictor, we further use the VLA flow matching uncertainty of $\pi_{0.5}$ as the triggering signal for human intervention by following \cite{lee2025diffdagger}. For the base VLA, the protocol objects are present in the original data $\mathcal{D}_0$. To further test VLA generalizability over unseen objects, we also include the case where VLA policy is applied to novel objects. %
Note that neither VLA baseline is trained on human ASK/EXECUTE labels. Missed and unnecessary ASKs are reported at the $\mathcal D_{\mathrm{cal}}$ threshold for a $10\%$ missed-intervention tolerance, and AUROC measures ranking independently of the threshold.

Table~\ref{tab:fixed_test_results} shows that the gain comes from explicit relational features rather than graph structure alone. The node-only GNN obtains $0.776\pm0.035$ AUROC, close to the full-input MLP ($0.753\pm0.035$), while Deep Sets reaches $0.857\pm0.005$, so neither message passing nor node-level structure alone accounts for the gain. Adding explicit relation features improves both relational architectures: the edge-aware Transformer reaches $0.901\pm0.012$, while the rich-edge GNN reaches $0.921\pm0.009$ and reduces missed ASKs from $21.8$ for the node-only GNN to $5.2$. The edge-aware Transformer produces a comparable number of unnecessary ASKs, but its lower AUROC and higher missed ASK count indicate that it ranks intervention-requiring samples less reliably. For the VLA FM uncertainty baselines, each candidate chunk is scored by averaging over 16 random noise--timestep pairs, repeated over five Monte Carlo seeds. Their AUROCs remain near chance ($0.535\pm0.022$ and $0.523\pm0.024$), suggesting that VLA FM uncertainty alone is not a reliable intervention signal in our scenarios.

\begin{table}[t]
\centering
\caption{ASK/EXECUTE performance on the fixed test set at the
threshold calibrated on $\mathcal D_{\mathrm{cal}}$ with a 10\%
missed-intervention tolerance. Results are mean $\pm$ standard
deviation over five seeds.}
\label{tab:fixed_test_results}
\resizebox{\columnwidth}{!}{%
\begin{tabular}{lccc}
\toprule
Method &
Missed ASK &
Unnec.\ ASK &
AUROC \\
\midrule

VLA FM uncertainty (Base)
& $10.4 \pm 3.6$
& $36.2 \pm 2.9$
& $0.535 \pm 0.022$ \\

VLA FM uncertainty (Novel object)
& $5.0 \pm 2.9$
& $41.8 \pm 3.6$
& $0.523 \pm 0.024$ \\

\midrule

Geometry/state
& $19.6 \pm 7.4$
& $10.4 \pm 8.2$
& $0.810 \pm 0.022$ \\

Full-input MLP
& $16.2 \pm 5.1$
& $14.0 \pm 3.6$
& $0.753 \pm 0.035$ \\

Deep Sets
& $8.6 \pm 5.4$
& $11.8 \pm 5.2$
& $0.857 \pm 0.005$ \\

Node-only GNN
& $21.8 \pm 1.8$
& $10.4 \pm 5.0$
& $0.776 \pm 0.035$ \\

Edge-aware Transformer
& $7.6 \pm 4.2$
& $\mathbf{9.6 \pm 2.1}$
& $0.901 \pm 0.012$ \\

\textbf{Rich-edge GNN (ours)}
& $\mathbf{5.2 \pm 1.9}$
& $9.8 \pm 2.8$
& $\mathbf{0.921 \pm 0.009}$ \\
\bottomrule
\end{tabular}%
}
\end{table}

\subsubsection{Human Effort Comparison}
\label{sec:exp_effort}

We then test whether the learned ASK policy reduces human effort at a fixed missed-intervention tolerance. We compare against Random ASK and continuous supervision. Random ASK queries candidates uniformly at random, and continuous supervision reviews every candidate. Periodic ASK is not included here because its miss count cannot be adjusted to a given tolerance, and it is evaluated under a fixed query budget in Section~\ref{sec:exp_vla}.

In addition to fixed-test evaluation, we use grouped five-fold out-of-fold (OOF) evaluation on 300 samples, keeping all samples from the same episode in one fold. Models are trained on four folds and evaluated on the fifth, rotating the held-out fold to obtain one OOF prediction per sample. We repeat training with five random seeds and report the mean and standard deviation. For each learned method, we sweep the decision threshold and select the operating point that matches the target empirical missed-intervention rate.

\begin{figure}[ht]
\centering
\begin{subfigure}[b]{0.490\linewidth}
    \centering
    \includegraphics[width=\linewidth]{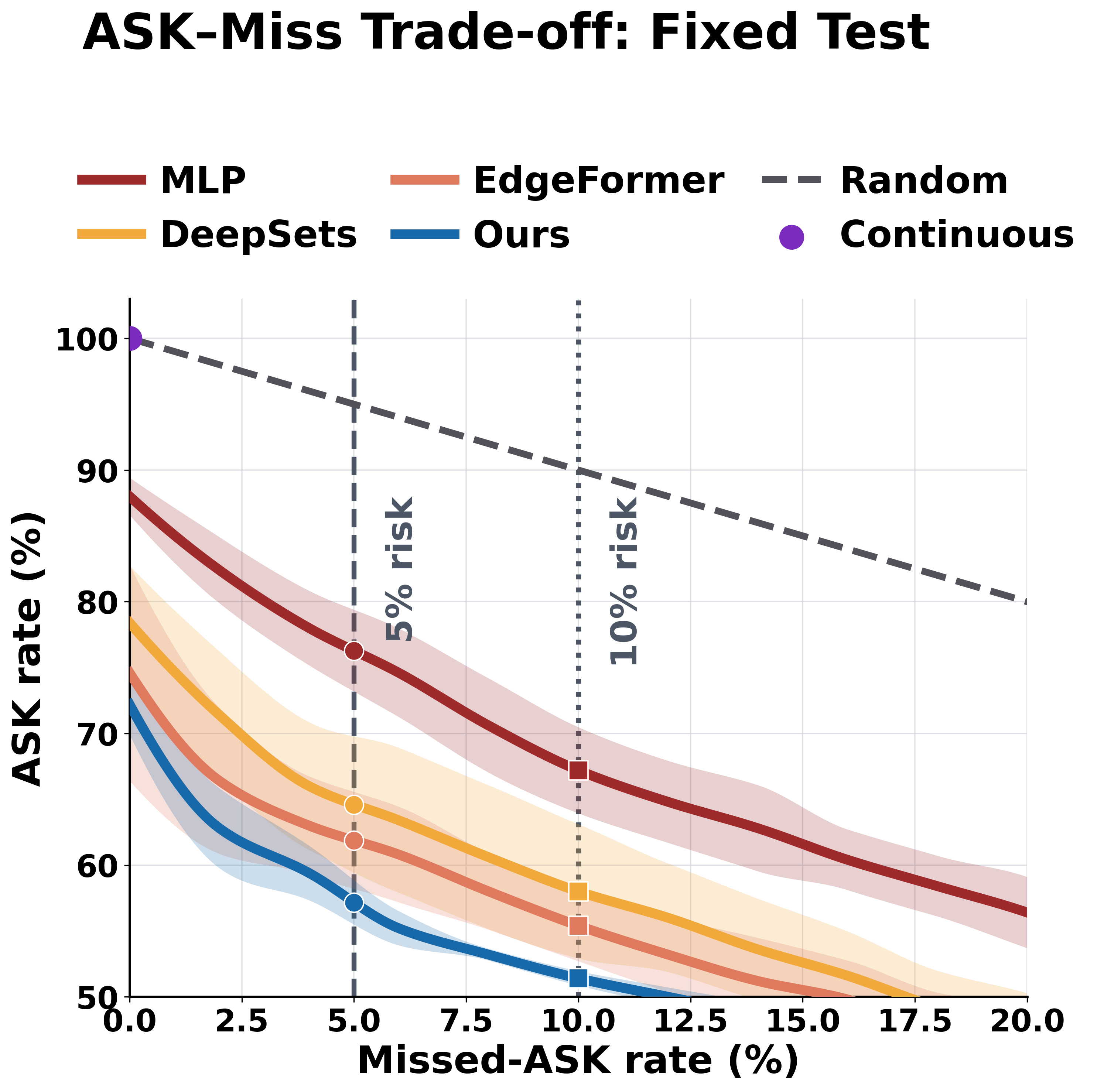}
    \caption{}
    \label{fig:query_risk_fixed}
\end{subfigure}
\hfill
\begin{subfigure}[b]{0.490\linewidth}
    \centering
    \includegraphics[width=\linewidth]{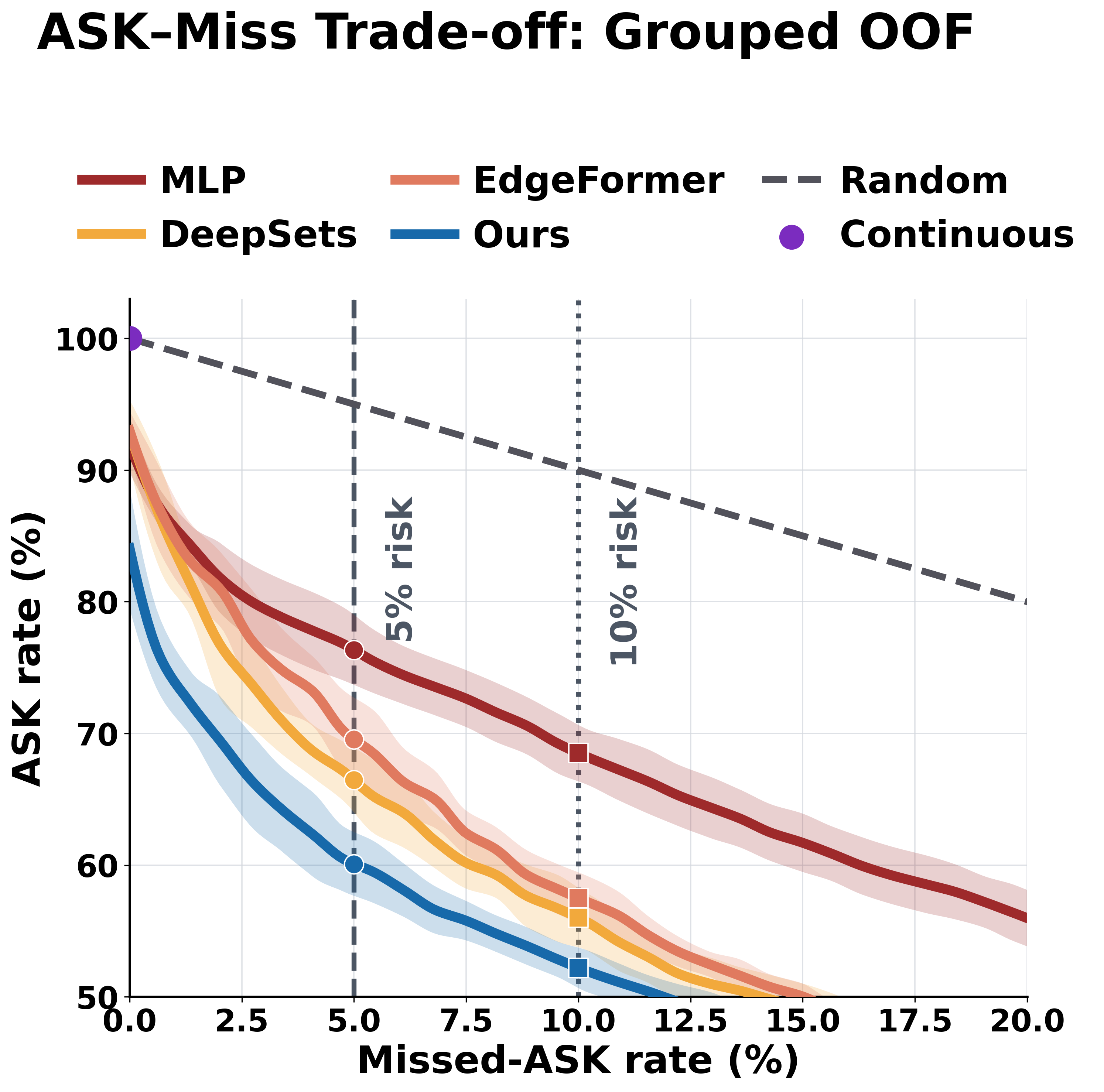}
    \caption{}
    \label{fig:human effort}
\end{subfigure}
\caption{ASK rate versus missed-ASK rate on (a) the fixed test set and (b) grouped five-fold out-of-fold evaluation. ProtoAsk achieves lower ASK rates than the baselines across matched missed-ASK rates.}
\label{fig:5and10}
\end{figure}

Table \ref{tab:human_effort_eps010} compares ASK counts at 10\% missed-intervention tolerances. At the 10\% operating point, our method requires $51.4\pm0.5$ ASKs on the fixed test set and $158.6\pm4.0$ under grouped OOF evaluation, compared with 90 and 271 for Random ASK, respectively. The same trend holds at the stricter 5\% operating point in Fig.~\ref{fig:5and10}, where our method again achieves the lowest ASK count among the learned and non-continuous strategies at the target miss count.

\begin{table}[t]
\centering
\caption{Human supervision effort at a 10\% missed-ASK tolerance. Learned methods are evaluated at threshold-swept operating points matching the target missed-ASK rate.}
\label{tab:human_effort_eps010}
\resizebox{\columnwidth}{!}{%
\begin{tabular}{lcccc}
\toprule
& \multicolumn{2}{c}{Fixed Test ($n=100$)}
& \multicolumn{2}{c}{Grouped OOF ($n=300$)} \\
\cmidrule(lr){2-3}\cmidrule(lr){4-5}
Method
& ASKs & Missed ASK
& ASKs & Missed ASK \\
\midrule
Random ASK
& $90$ & $5/50$
& $271$ & $14/147$ \\

Continuous supervision
& $100$ & $0/50$
& $300$ & $0/147$ \\
\midrule
Full-input MLP
& $67.2 \pm 3.3$ & $5/50$
& $207.8 \pm 6.8$ & $14/147$ \\

Deep Sets
& $58.0 \pm 5.1$ & $5/50$
& $170.2 \pm 7.6$ & $14/147$ \\

Edge-aware Transformer
& $55.4 \pm 2.7$ & $5/50$
& $174.6 \pm 5.7$ & $14/147$ \\

\textbf{Ours}
& $\mathbf{51.4 \pm 0.5}$ & $5/50$
& $\mathbf{158.6 \pm 4.0}$ & $14/147$ \\
\bottomrule
\end{tabular}%
}

\end{table}

\subsubsection{Learning from Human Feedback}
\label{sec:exp_feedback}

Human reviews collected during execution are added to $\mathcal D_{\mathrm{ask}}$ and reused to update the ASK predictor. We therefore evaluate whether this feedback improves ASK prediction as more reviewed samples become available. Starting from 90 labeled samples, we add feedback in six rounds of 10 samples and retrain the predictor on the accumulated dataset after each round. The calibration and test sets are kept fixed throughout the experiment.

\begin{figure}[ht]
\centering
\begin{subfigure}[b]{0.49\linewidth}
    \centering
    \includegraphics[width=\linewidth]{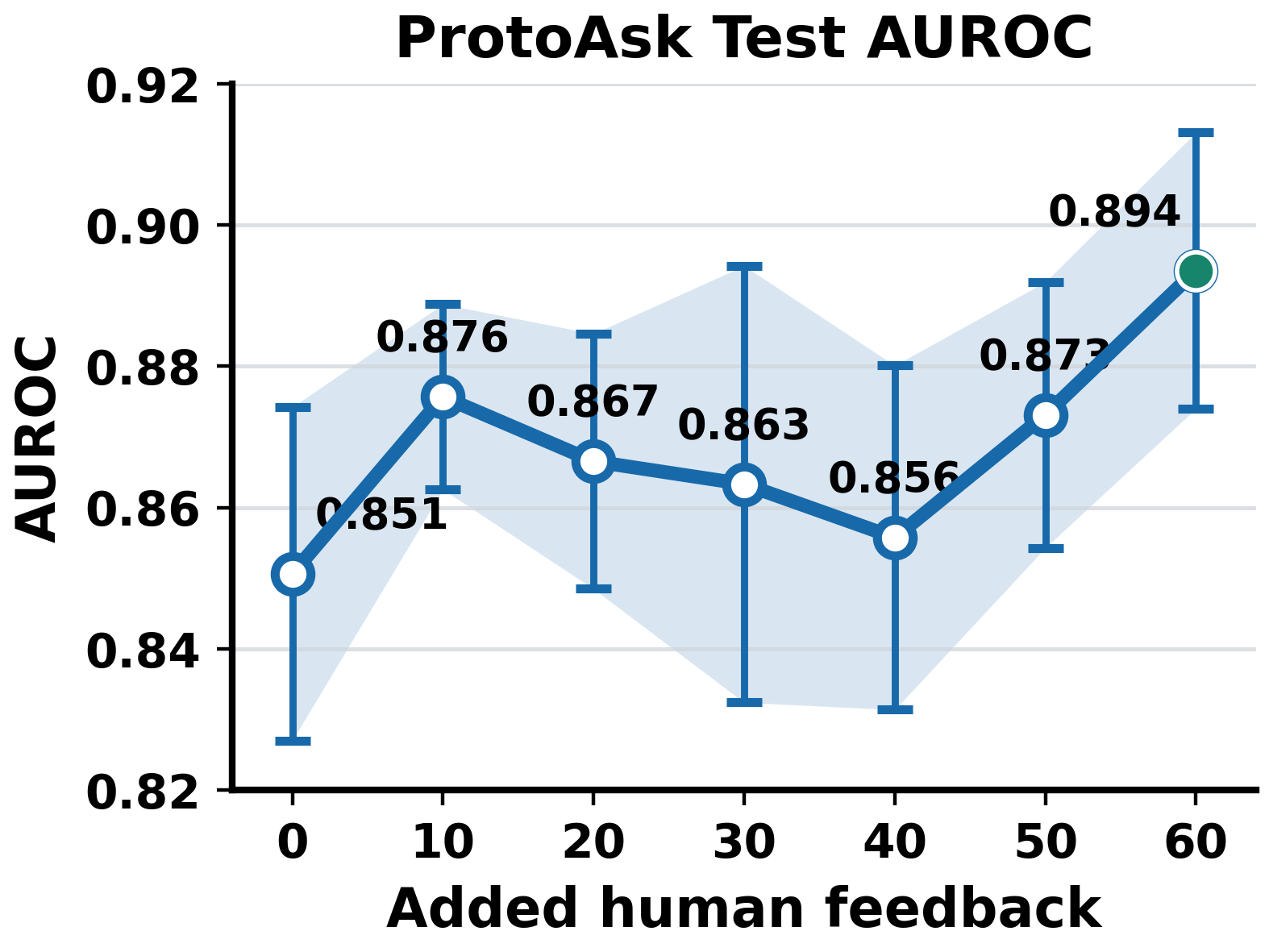}
    \caption{}
    \label{fig:feedback_auroc}
\end{subfigure}
\hfill
\begin{subfigure}[b]{0.49\linewidth}
    \centering
    \includegraphics[width=\linewidth]{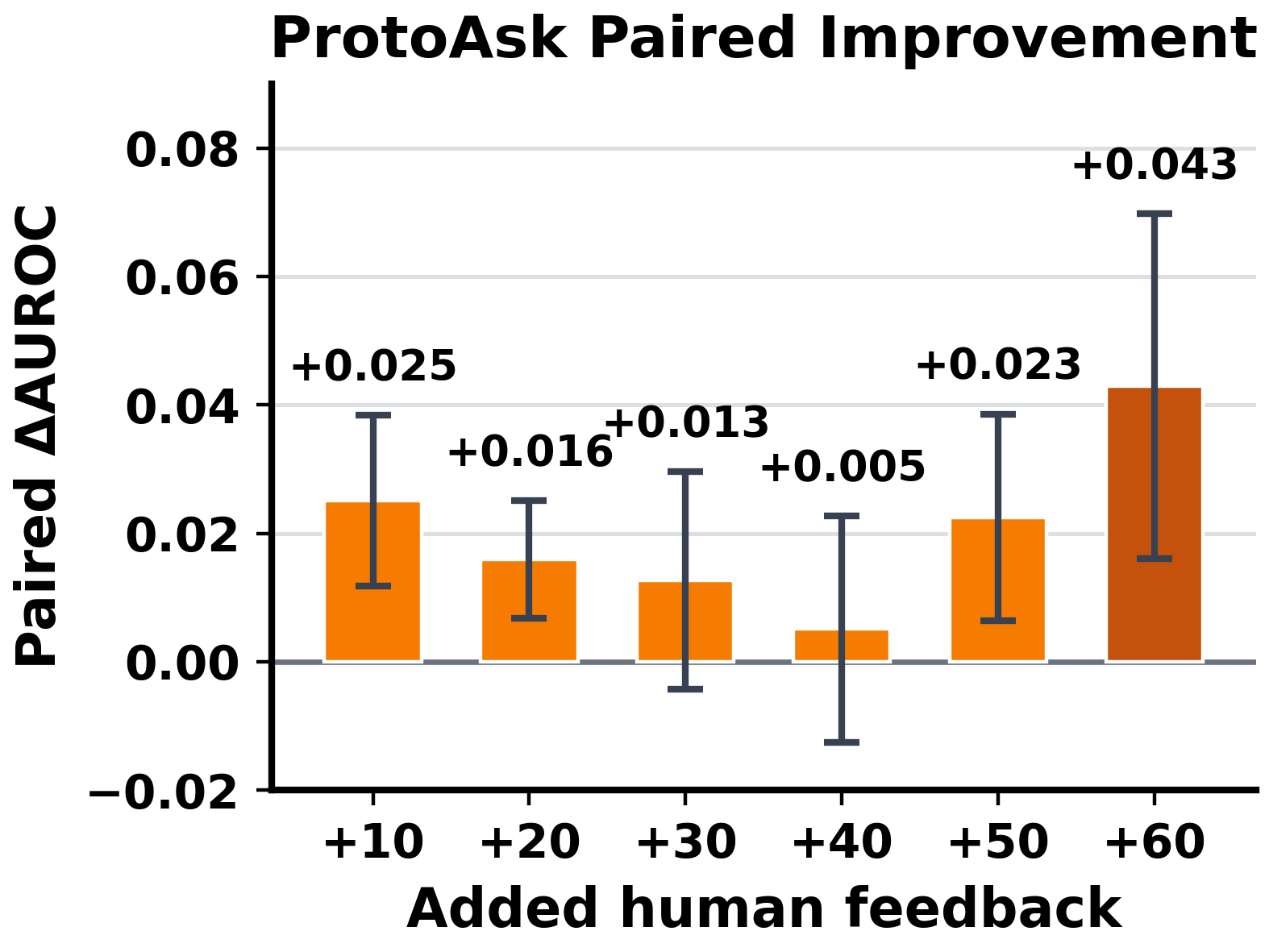}
    \caption{}
    \label{fig:feedback_delta}
\end{subfigure}
\caption{Effect of additional human feedback on ASK prediction. (a) Test AUROC after incremental feedback updates. (b) Paired AUROC improvement over the initial predictor trained on 90 samples.}
\label{fig:feedback_adaptation}
\end{figure}

As shown in Fig.~\ref{fig:feedback_adaptation}, AUROC does not increase after every round but improves overall as more human feedback is incorporated. Test AUROC increases from $0.851$ with 90 labeled samples to $0.894$ with 150 samples, corresponding to a paired improvement of $+0.043$. This result shows that the feedback collected during deployment can be reused to improve subsequent ASK prediction.

\subsubsection{Transfer to Unseen Objects and Scene Configurations}
\label{sec:exp_general}

Next, we test whether the learned decision rule transfers to objects and scene configurations that differ from those observed during training. To create this distribution shift, we separately collect 57 new samples using different object types and substantially different object placements from those in the training data. We compare these against a matched set of 57 in-domain samples drawn from the same protocols, so the two AUROC values are computed on equal-sized sets. As shown in Table~\ref{tab:source_generalization}, our method achieves 0.915 ± 0.013 AUROC on new scenes, compared with 0.923 ± 0.020 in-domain. The resulting drop of 0.008 is smaller than for the other representations, indicating that the learned context–action relations transfer more reliably when object appearance changes.

\subsubsection{VLA Refinement}
\label{sec:exp_vla}

\begin{table}[t]
\centering
\caption{Transfer to 57 new samples containing objects absent from training, each compared against 57 matched in-domain samples. Ours retains the highest AUROC with the smallest drop from in-domain to new objects.}
\label{tab:source_generalization}
\resizebox{\columnwidth}{!}{%
\begin{tabular}{lccc}
\toprule
Method
& In-domain
& New objects
& $\Delta$ \\
\midrule
Full-input MLP
& $0.726 \pm 0.017$
& $0.657 \pm 0.071$
& $-0.069$ \\
Deep Sets
& $0.808 \pm 0.015$
& $0.765 \pm 0.024$
& $-0.043$ \\
Edge-aware Transformer
& $0.871 \pm 0.102$
& $0.847 \pm 0.112$
& $-0.024$ \\
Node-only GNN
& $0.795 \pm 0.038$
& $0.728 \pm 0.035$
& $-0.067$ \\
\textbf{Ours}
& $\mathbf{0.923 \pm 0.020}$
& $\mathbf{0.915 \pm 0.013}$
& $\mathbf{-0.008}$ \\
\bottomrule
\end{tabular}%
}
\end{table}

\begin{table}[t]
\centering
\caption{P1 VLA refinement over 50 real-robot trials per policy. ProtoAsk achieves the highest compliant transport and compliant task success while retaining comparable task success.}
\label{tab:vla_refinement}
\resizebox{\columnwidth}{!}{%
\begin{tabular}{lcccc}
\toprule
Policy
& Compliant transport
& Task success
& Compliant task success \\
\midrule
Base VLA
& 0/50 (0\%)
& 32/50 (64\%)
& 0/50 (0\%) \\

Replay-only
& 0/50 (0\%)
& 38/50 (76\%)
& 0/50 (0\%) \\

Random ASK
& 15/50 (30\%)
& 29/50 (58\%)
& 13/50 (26\%) \\

Periodic ASK
& 26/50 (52\%)
& 36/50 (72\%)
& 22/50 (44\%) \\

\textbf{ProtoAsk}
& \textbf{44/50 (88\%)}
& \textbf{36/50 (72\%)}
& \textbf{35/50 (70\%)} \\
\bottomrule
\end{tabular}%
}
\end{table}

Beyond updating the ASK predictor, human interventions in $\mathcal D_{\mathrm{ask}}$ also provide corrected action targets for VLA adaptation. We evaluate this second use of human feedback on P1 by comparing \textsc{Random-ASK}, \textsc{Periodic-ASK}, and \textsc{ProtoAsk} under the same budget of 40 human queries over a pool of 128 P1 samples. A correction is obtained when a queried candidate requires intervention. We also include the base VLA and a replay-only control fine-tuned on $\mathcal D_0$ alone. We report three outcomes: compliant transport requires no overflight of the sensitive object, task success requires completion of the original manipulation task, and compliant task success requires both.

Table~\ref{tab:vla_refinement} reports 50 real-robot trials for each resulting policy. From the same 40 queries, \textsc{Random-ASK}, \textsc{Periodic-ASK}, and \textsc{ProtoAsk} obtain 16, 24, and 38 corrections, respectively, with compliant transport rates of 30\%, 52\%, and 88\%. The ProtoAsk-refined policy achieves 70\% compliant task success while retaining 72\% overall task success. In contrast, neither the base VLA nor replay-only training achieves compliant transport. These results show that ProtoAsk can reuse the same human interactions to obtain corrective supervision for policy refinement, without separately collecting correction data.

\section{Conclusion}
We introduce ProtoAsk, a protocol-aware human-intervention framework that actively queries a human for intervention when the pretrained VLA policy violates a set of lab operation protocols that are unknown \textit{a priori} to the controller. The major contribution is the ASK predictor, which predicts whether the lab protocols are violated and human intervention is needed. It maintains a context--action relational graph capturing candidate motion, observed objects, post-proposal scene changes, and interaction history, and is therefore able to implicitly capture information about the lab protocols from online human intervention data. When intervention is requested, the corrective human demonstration is further used to fine-tune the pretrained VLA so that it progressively adapts to meet the lab protocols. The performance of ProtoAsk is validated in a variety of experiments. The results show that ProtoAsk requires significantly fewer human queries than the baseline methods. Further, it improves the protocol-compliant rate using a limited number of corrective human demonstrations. Future work will extend ProtoAsk to more diverse laboratory tasks and protocol structures.

\bibliographystyle{IEEEtran}  
\bibliography{references} 

\begin{thebibliography}{10}
\providecommand{\url}[1]{#1}
\csname url@samestyle\endcsname
\providecommand{\newblock}{\relax}
\providecommand{\bibinfo}[2]{#2}
\providecommand{\BIBentrySTDinterwordspacing}{\spaceskip=0pt\relax}
\providecommand{\BIBentryALTinterwordstretchfactor}{4}
\providecommand{\BIBentryALTinterwordspacing}{\spaceskip=\fontdimen2\font plus
\BIBentryALTinterwordstretchfactor\fontdimen3\font minus
  \fontdimen4\font\relax}
\providecommand{\BIBforeignlanguage}[2]{{%
\expandafter\ifx\csname l@#1\endcsname\relax
\typeout{** WARNING: IEEEtran.bst: No hyphenation pattern has been}%
\typeout{** loaded for the language `#1'. Using the pattern for}%
\typeout{** the default language instead.}%
\else
\language=\csname l@#1\endcsname
\fi
#2}}
\providecommand{\BIBdecl}{\relax}
\BIBdecl

\bibitem{tom2024sdl}
G.~Tom \emph{et~al.}, ``Self-driving laboratories for chemistry and materials
  science,'' \emph{Chemical Reviews}, vol. 124, no.~16, pp. 9633--9732, 2024.

\bibitem{burger2020mobile}
B.~Burger \emph{et~al.}, ``A mobile robotic chemist,'' \emph{Nature}, vol. 583,
  pp. 237--241, 2020.

\bibitem{labvla}
B.~Ren, X.~Liu, X.~Chen, Y.~Liu, C.~Li, D.~Gao, Z.~Su, J.~Xing, Z.~Xue, R.~Li
  \emph{et~al.}, ``Lab{V}{L}{A}: Grounding vision-language-action models in
  scientific laboratories,'' \emph{arXiv preprint arXiv:2606.13578}, 2026.

\bibitem{kim2025openvla}
M.~J. Kim \emph{et~al.}, ``{OpenVLA}: An open-source vision-language-action
  model,'' in \emph{Proc. Conf. Robot Learn. (CoRL)}, vol. 270, 2025, pp.
  2679--2713.

\bibitem{ghosh2024octo}
D.~Ghosh \emph{et~al.}, ``{Octo}: An open-source generalist robot policy,'' in
  \emph{Proc. Robot.: Sci. Syst. (RSS)}, 2024.

\bibitem{black2025pi0}
K.~Black \emph{et~al.}, ``{$\pi_0$}: A vision-language-action flow model for
  general robot control,'' in \emph{Proc. Robot.: Sci. Syst. (RSS)}, 2025.

\bibitem{black2025pi05}
------, ``{$\pi_{0.5}$}: A vision-language-action model with open-world
  generalization,'' in \emph{Proc. Conf. Robot Learn. (CoRL)}, vol. 305, 2025,
  pp. 17--40.

\bibitem{li2026pointvla}
C.~Li, J.~Wen, Y.~Peng, Y.~Peng, and Y.~Zhu, ``{PointVLA}: Injecting the {3D}
  world into vision-language-action models,'' \emph{IEEE Robot. Autom. Lett.},
  vol.~11, no.~3, pp. 2506--2513, 2026.

\bibitem{hanyu2026slotvla}
T.~Hanyu \emph{et~al.}, ``{SlotVLA}: Towards modeling of object-relation
  representations in robotic manipulation,'' in \emph{Proc. IEEE Int. Conf.
  Robot. Autom. (ICRA)}, 2026.

\bibitem{zhang2025safevla}
B.~Zhang \emph{et~al.}, ``{SafeVLA}: Towards safety alignment of
  vision-language-action model via constrained learning,'' in \emph{Adv. Neural
  Inf. Process. Syst. (NeurIPS)}, vol.~38, 2025.

\bibitem{jung2025rail}
W.~Jung \emph{et~al.}, ``{RAIL}: Reachability-aided imitation learning for safe
  policy execution,'' in \emph{Proc. IEEE Int. Conf. Robot. Autom. (ICRA)},
  2025, pp. 3582--3589.

\bibitem{xu2025faildetect}
C.~Xu \emph{et~al.}, ``Can we detect failures without failure data?
  {Uncertainty}-aware runtime failure detection for imitation learning
  policies,'' in \emph{Proc. Robot.: Sci. Syst. (RSS)}, 2025.

\bibitem{liu2025robot}
H.~Liu, S.~Nasiriany, L.~Zhang, Z.~Bao, and Y.~Zhu, ``Robot learning on the
  job: Human-in-the-loop autonomy and learning during deployment,'' \emph{The
  International Journal of Robotics Research}, vol.~44, no. 10-11, pp.
  1727--1742, 2025.

\bibitem{ross2011dagger}
S.~Ross, G.~J. Gordon, and J.~A. Bagnell, ``A reduction of imitation learning
  and structured prediction to no-regret online learning,'' in \emph{Proc. Int.
  Conf. Artif. Intell. Stat. (AISTATS)}, vol.~15, 2011, pp. 627--635.

\bibitem{hoque2021thriftydagger}
R.~Hoque, A.~Balakrishna, E.~Novoseller, A.~Wilcox, D.~S. Brown, and
  K.~Goldberg, ``{ThriftyDAgger}: Budget-aware novelty and risk gating for
  interactive imitation learning,'' in \emph{Proc. Conf. Robot Learn. (CoRL)},
  2021, pp. 598--608.

\bibitem{hoque2021lazydagger}
R.~Hoque \emph{et~al.}, ``{LazyDAgger}: Reducing context switching in
  interactive imitation learning,'' in \emph{Proc. IEEE Int. Conf. Autom. Sci.
  Eng. (CASE)}, 2021, pp. 502--509.

\bibitem{igbinedion2024askhelp}
I.~Igbinedion and S.~Karaman, ``Learning when to ask for help: Efficient
  interactive navigation via implicit uncertainty estimation,'' in \emph{Proc.
  IEEE Int. Conf. Robot. Autom. (ICRA)}, 2024, pp. 9593--9599.

\bibitem{lee2025diffdagger}
S.-W. Lee, X.~Kang, and Y.-L. Kuo, ``{Diff-DAgger}: Uncertainty estimation with
  diffusion policy for robotic manipulation,'' in \emph{Proc. IEEE Int. Conf.
  Robot. Autom. (ICRA)}, 2025, pp. 4845--4852.

\bibitem{banerjee2025ask}
R.~Banerjee \emph{et~al.}, ``To ask or not to ask: Human-in-the-loop contextual
  bandits with applications in robot-assisted feeding,'' in \emph{Proc. IEEE
  Int. Conf. Robot. Autom. (ICRA)}, 2025, pp. 1378--1384.

\bibitem{radford2021learning}
A.~Radford, J.~W. Kim, C.~Hallacy, A.~Ramesh, G.~Goh, S.~Agarwal, G.~Sastry,
  A.~Askell, P.~Mishkin, J.~Clark, G.~Krueger, and I.~Sutskever, ``Learning
  transferable visual models from natural language supervision,'' in
  \emph{International Conference on Machine Learning}, 2021, pp. 8748--8763.

\bibitem{yoloe}
A.~Wang, L.~Liu, H.~Chen, Z.~Lin, J.~Han, and G.~Ding, ``{YOLOE}: Real-time
  seeing anything,'' in \emph{Proceedings of the IEEE/CVF International
  Conference on Computer Vision (ICCV)}, 2025.

\bibitem{zaheer2017deepsets}
M.~Zaheer, S.~Kottur, S.~Ravanbakhsh, B.~P{\'o}czos, R.~Salakhutdinov, and
  A.~J. Smola, ``Deep sets,'' in \emph{Advances in Neural Information
  Processing Systems}, vol.~30, 2017.

\bibitem{ying2021transformers}
C.~Ying, T.~Cai, S.~Luo, S.~Zheng, G.~Ke, D.~He, Y.~Shen, and T.-Y. Liu, ``Do
  transformers really perform badly for graph representation?'' in
  \emph{Advances in Neural Information Processing Systems}, vol.~34, 2021, pp.
  28\,877--28\,888.

\end{thebibliography}
\end{document}